\documentclass[11pt]{article}

\usepackage{acl}
\usepackage{times,latexsym}
\usepackage[T1]{fontenc}
\usepackage[utf8]{inputenc}
\usepackage{microtype,graphicx}
\IfFileExists{inconsolata.sty}
{\usepackage{inconsolata}}{}
\usepackage{float}
\usepackage{amsmath,amssymb,booktabs}
\usepackage{xcolor}
\definecolor{checkblue}{HTML}{0048B0}
\usepackage{caption}
\usepackage{fvextra}
\usepackage{cuted}

\newcommand{\method}{\textit{Before Words}}

\title{Before Words: Path Signatures for Pre-Generation\\
Error Prediction in Language Models}

\author{
Muhammad Saif\textsuperscript{*} \quad
Saad Bin Ather\textsuperscript{*} \quad
Ali Hassan Khan\textsuperscript{*} \\
\textbf{Maryam Bashir} \quad
\textbf{Hajra Waheed} \\
FAST-NUCES, Lahore, Pakistan \\
\small\texttt{\{l230969,l230838,l230924\}@lhr.nu.edu.pk}\\
\small\texttt{\{maryam.bashir,hajra.waheed\}@nu.edu.pk}
}

\begin{document}

\maketitle
\renewcommand{\thefootnote}{*}
\footnotetext{Equal contribution.}
\renewcommand{\thefootnote}{\arabic{footnote}}
% ==================================================
% ABSTRACT
% ==================================================

\begin{abstract}
Predicting errors before a language model generates an answer could help determine when to retrieve supporting evidence or defer a response. We introduce Before Words, a probe that estimates the risk of an incorrect answer from a single forward pass over the prompt. The way a model’s internal representations change across layers may provide early indications of an incorrect answer. We follow the hidden state of the final prompt token through successive transformer layers and represent the sequence of updates as a path. Using path signatures, we capture interactions between changes that occur at different stages of this path. A small classifier then uses these features to predict answer correctness. Across three language models and three closed-book question answering datasets, Before Words achieves higher mean test AUROC than the strongest of four baselines in all nine settings, with an average gain of 0.0124. Our analysis shows that the path through the layers carries predictive information beyond its endpoint, suggesting that the evolution of internal representations is useful for anticipating errors before generation.
\end{abstract}

% ==================================================
% INTRODUCTION
% ==================================================

\section{Introduction}
\label{sec:intro}

A question answering system may need to decide whether
to retrieve evidence before a large language model (LLM)
answers. Methods that compare sampled responses or measure
their semantic agreement require the model to generate
answers first \citep{manakul2023selfcheckgpt,farquhar2024detecting}.
An estimate of error risk from the prompt alone could
guide this decision before decoding begins.

Hidden states carry information about the truthfulness
of statements \citep{azaria2023}. At the final prompt
token, they can also predict semantic uncertainty before
generation \citep{kossen2024}. A probe can pool these
states across layers, leaving the changes between them
implicit. Recent studies track these changes directly
\citep{zhang2025icr,damirchi2026,jeong2026}.
We ask whether explicitly encoding the order in which
different coordinates change improves prediction beyond
what a probe can learn from the updates themselves.

\begin{figure}[H]
    \centering
    \includegraphics[width=\columnwidth]{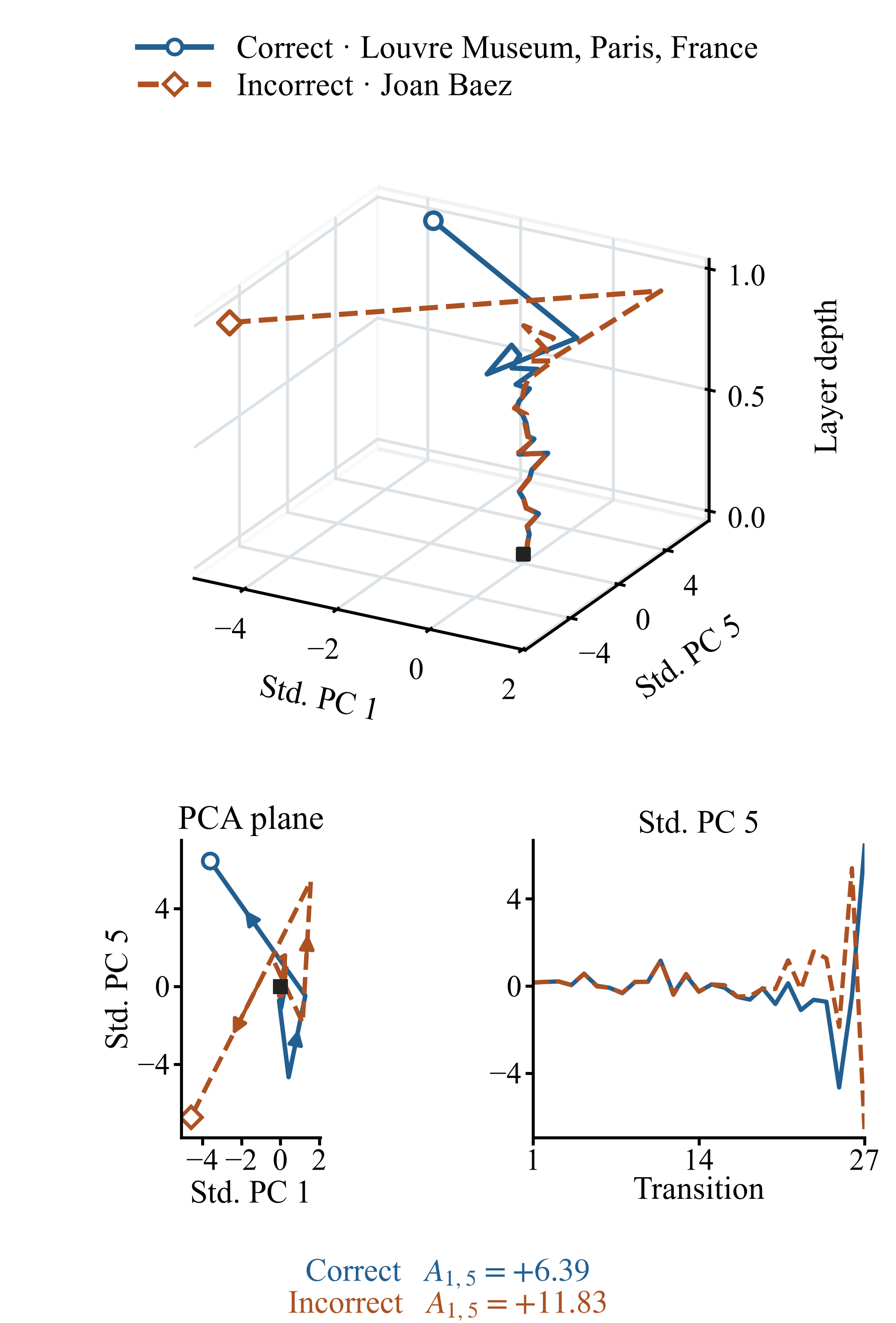}
    \caption{Qwen2.5-1.5B-Instruct on two Natural Questions
    examples. The trajectories diverge in later layers.
    $A_{1,5}$ is the signed area in the PC1--PC5 plane.}
    \label{fig:trajectories}
\end{figure}

Figure~\ref{fig:trajectories} traces the updates for
two questions. Qwen answers one correctly and the
other incorrectly.
The updates follow similar paths in early layers but
diverge later. In the plane of the first and fifth
principal components, the signed area is $+6.39$ for
the correct answer and $+11.83$ for the incorrect one.
This area depends on the order of changes along the
two axes \citep{chevyrev2016}.

\paragraph{Contributions.}
We introduce \method{}, a probe that represents layer
updates at the final prompt token as a path.
A path signature captures ordered interactions among
the projected coordinates. A small classifier uses
this signature to rank questions by error risk after
one forward pass over the prompt. Projection width
controls how many components we retain from each
update. Signature degree controls the order of the
interactions among these components.

Across three models and three closed-book datasets,
\method{} improves mean test AUROC over the strongest
of four baselines by 0.0019 to 0.0297. The preferred
projection width varies by model, while degree two
outperforms degree three in 34 of 36 matched comparisons.
We also test how reordering the updates affects prediction
and how well a probe trained on Natural Questions
transfers to two other datasets.

% ==================================================
% RELATED WORK
% ==================================================

\section{Related Work}
\label{sec:related}

\subsection{Pre-Generation Error Prediction}

A model can repeat the same incorrect answer
\citep{ganesh2026rethinking}. SelfCheckGPT compares
a response with additional samples
\citep{manakul2023selfcheckgpt}, while semantic entropy
measures variation in meaning \citep{farquhar2024detecting}.
Other methods assess individual statements
\citep{azaria2023} or locate factual errors
\citep{kletz2025better}.

In one experiment, \citet{kossen2024} estimate semantic
entropy from the final input token before decoding.
FactCheckmate uses prompt activations to predict
hallucinations and guide an intervention
\citep{alnuhait2025factcheckmate}.
\citet{bakos2026routing} study how activations distinguish
correct answers, hallucinations, and abstentions.
\citet{miftakhova2026soft} train an attention probe on
question-level error rates from repeated samples.
A question with a high error rate can still yield a
correct answer on a given run. Predicting that outcome
is a distinct task.

\subsection{Tracking Changes Across Layers}

HalluTracer averages logits from layer-specific probes
\citep{guo2026hallutracer}. ICR Probe measures how
individual transformer components contribute to residual
stream updates \citep{zhang2025icr}. CHARM models token
interactions through message passing on an attention
graph \citep{charm2026}.

TemHal tracks factual tokens across layers
\citep{zhang2026temhal}. Other studies examine
displacements between hidden states \citep{damirchi2026},
step lengths, turning angles, and subspace drift
\citep{jeong2026}. How much the order of coordinate
changes adds to these features remains unclear.

A probe may also learn patterns specific to its training
questions. PRISM uses prompts to improve cross-domain
transfer \citep{zhang2025prism}. \citet{mrykhin2026pep}
report that transfer remains difficult even with learned
prompt embeddings.

\subsection{Path Signatures in NLP}

Path signatures originate in the work of
\citet{chen1954iterated} on iterated integrals and
later became central to the theory of rough paths
developed by \citet{lyons1998differential}.
In machine learning, signatures provide a way to
represent sequential data while preserving information
about the order in which different coordinates change
\citep{chevyrev2016,kidger2019}.
The choice of coordinates determines which interactions
they capture \citep{morrill2020generalised}.

In NLP, \citet{tseriotou2023,tseriotou2024signetworks}
use path signatures to track changes across messages
and conversational turns. \citet{singh2026lexical}
construct paths from word embeddings and study how
projection width and signature degree affect measures
of lexical similarity.

These studies construct paths from linguistic units.
\method{} instead follows the evolution of a single
prompt through the layers of a transformer. We examine
whether the ordered interactions captured by a path
signature provide predictive information beyond hidden
states, layer updates, and trajectory geometry.
\section{Method}
\label{sec:method}

A single prompt pass gives one hidden state per
transformer block at the final prompt token. We keep
the language model frozen and fit only the preprocessing
steps and the classifier.

\subsection{From Layer Updates to a Path}

Let $h_\ell(q)\in\mathbb{R}^{D}$ be the hidden state
at the final prompt token after block $\ell$, where
$\ell=1,\ldots,L$. We exclude the embedding layer and
omit $q$ below. The update between consecutive blocks is
\begin{equation}
\Delta_\ell=h_{\ell+1}-h_\ell,
\quad 1\leq\ell<L.
\label{eq:update}
\end{equation}

Qwen's 28 blocks give 27 updates of dimension 1,536.
Llama and Gemma have 16 and 26 blocks, giving 15
and 25 updates, respectively.

\paragraph{Projection.}
Incremental principal component analysis (PCA) reduces
each unscaled update to 16 dimensions. A second PCA
uses a full singular value decomposition to retain
$r\in\{5,8,12,16\}$ components. Both stages apply even
at $r=16$ and use all $L-1$ updates from each training
question. Standardizing each projected coordinate by
its training mean and standard deviation gives $z_\ell$.
All fitted transformations stay fixed for validation
and testing.

\paragraph{Path construction.}
We append the normalized layer depth $t_\ell$ to each
projected update $z_\ell$ to form a vertex,
\begin{equation}
t_\ell=\frac{\ell-1}{L-2},
\qquad
p_\ell=(z_\ell,t_\ell)\in\mathbb{R}^{r+1}.
\label{eq:vertices}
\end{equation}

Starting at $p_0=\mathbf{0}$, we join successive
vertices by straight lines in layer order. The resulting
piecewise linear path $X$ has $L$ vertices. For Qwen,
the 27 updates and the origin form a path of size
$28\times(r+1)$. Both $p_0$ and $p_1$ have depth zero.
Each update is a vertex, so the projected displacement
for $\ell\geq2$ is $z_\ell-z_{\ell-1}$.
Summing the updates would change the path and its endpoint.

\subsection{Ordered Interactions in the Signature}
\label{sec:sig}

Let $X:[0,1]\rightarrow\mathbb{R}^{d}$, where $d=r+1$.
The parameter $u$ orders points along the path.
Layer depth is its last coordinate. The first two
signature levels are
\begin{align}
S^i(X)&=X^i(1)-X^i(0),
\label{eq:first}\\
S^{ij}(X)&=\int_{0<u<v<1}dX^i(u)\,dX^j(v).
\label{eq:second}
\end{align}

Since $X$ starts at zero, the first level records
only the final projected update and a constant depth
coordinate, $(z_{L-1},1)$. Paths with the same endpoint
therefore agree at the first level. At the second level,
$S^{ij}$ pairs earlier changes in coordinate $i$ with
later changes in $j$. Reversing the indices can change
the result.

\paragraph{Signed area.}
For two projected coordinates, the antisymmetric part
of the second level gives the signed area
\begin{equation}
A_{i,j}(X)=\frac{1}{2}
\left(S^{ij}(X)-S^{ji}(X)\right).
\label{eq:area}
\end{equation}

Counterclockwise traversal gives positive area.
For both paths in Figure~\ref{fig:trajectories}, this
calculation agrees with the shoelace formula.

\paragraph{Interactions with depth.}
For the depth coordinate $d$, Equation~\ref{eq:second}
gives the signed area under coordinate $i$ as depth
increases,
\begin{equation}
S^{id}(X)=\int_0^1 X^i(u)\,dX^d(u).
\label{eq:deptharea}
\end{equation}

\begin{figure}[t]
    \centering
    \includegraphics[width=\linewidth]{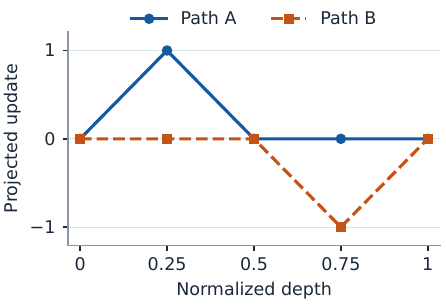}
    \caption{The paths share a first-level signature.
    Their areas with respect to depth are $+0.25$ for A
    and $-0.25$ for B.}
    \label{fig:example}
\end{figure}

This area can differ even when two paths end at the
same point (Figure~\ref{fig:example}).

\paragraph{Feature count.}
Degree two concatenates the first two levels.
Degree three adds all third-order iterated integrals.
Excluding the constant term, the feature count is
\begin{equation}
N_m(r)=\sum_{k=1}^{m}(r+1)^k.
\label{eq:size}
\end{equation}

Increasing the degree from two to three raises this
count from 42 to 258 at $r=5$ and from 306 to 5,219
at $r=16$.

\subsection{Predicting Answer Errors}
\label{sec:classifier}

A second standardization step rescales each signature
feature using its mean and standard deviation across
training questions. We retain features with zero training standard
deviation, such as $S^d=1$, and set their
standardized values to zero without division. Let $s_m(q)$ denote the resulting
vector. The multilayer perceptron (MLP) has two hidden
layers with 64 and 32 units. Both use ReLU followed
by dropout (0.30). The first layer also applies layer
normalization before ReLU. The MLP returns two logits,
with class 1 denoting an incorrect answer. The probe
ranks questions by the score
\begin{equation}
\hat{p}(q)=\operatorname{softmax}
\left(f_\theta(s_m(q))\right)_1.
\label{eq:score}
\end{equation}

The score is available before decoding. Generated
answers and references serve only to assign labels.

% ==================================================
% EXPERIMENTAL SETUP
% ==================================================

\section{Experimental Setup}
\label{sec:setup}

\subsection{Models and Datasets}

We evaluate Qwen2.5-1.5B-Instruct \citep{qwen2025},
Llama-3.2-1B-Instruct \citep{llama32}, and
Gemma-2-2B-IT \citep{gemma2} without supporting documents.
Each model answers the same 2,655 questions per dataset,
split into 1,858 training, 398 validation, and 399 test
questions.

All Natural Questions (NQ) splits come from the NQ-Open
development set \citep{nq2019,lee2019latent}.
For TriviaQA \citep{triviaqa2017} and HotpotQA
\citep{hotpotqa2018}, training questions come from the
official training sets. Two disjoint subsets of each
official validation set provide our validation and test
questions.

Each prompt requests one to five words. With sampling
disabled, each model generates one answer per question
and stops at an end-of-sequence token or 12 new tokens.
Appendix~\ref{app:generation} gives dataset versions,
sampling procedures, prompts, and generation settings.

\subsection{Answer Correctness}

We exclude NQ abstentions before assigning binary labels.
Only Llama on NQ had exclusions, with four in training,
one in validation, and one in testing. This left 1,854,
397, and 398 examples, respectively.
Table~\ref{tab:test_counts} gives the test label counts.

\paragraph{Hybrid labels.}
The main evaluation combines reference matching with
semantic judgments. A normalized exact match to any
reference alias counts as correct. For NQ, we also
accept eligible aliases that appear as a sequence of
whole tokens in the answer.
For the remaining cases, Qwen2.5-3B-Instruct judges
equivalence using the answer and reference aliases.
It marks uncertain cases as incorrect. All probes share
the same questions and labels within each comparison.
Transfer experiments also use normalized exact matching
alone.

\paragraph{Human evaluation.}
Two annotators independently assessed 100 responses.
They agreed on 95\% of labels (Cohen's $\kappa=0.90$).
Agreement with the judge ranged from 90\% to 95\%.
Appendix~\ref{app:labels} details normalization,
abstentions, judging, and human evaluation.

\subsection{Baseline Probes}

All four baselines read the final prompt token before
decoding. The \emph{hidden-state probe} uses every
block output, excluding embeddings. The
\emph{transition-only probe} uses successive differences.
The \emph{transition + geometry probe} adds four
descriptors of update magnitude and direction.
These three probes encode each input with normalized
depth and average the resulting features across layers.

The \emph{tuned flat MLP} concatenates projected updates
in layer order. The classifier can therefore learn
interactions directly from the projected coordinates.
This comparison tests whether encoding them explicitly
with a path signature improves prediction.
Appendix~\ref{app:baseline_inputs} reports dimensions,
descriptors, preprocessing, and tuning budgets.

\paragraph{Additional comparisons.}
On Qwen with NQ, we compare \method{} with CHARM
\citep{charm2026} and three sequence classifiers:
a one-dimensional convolutional neural network (1D-CNN), a bidirectional LSTM (BiLSTM), and a Transformer.
We report these additional comparisons on Qwen
with NQ using the same pre-generation
preprocessing protocol.

% ==================================================
% MAIN RESULTS TABLE
% ==================================================

\begin{table*}[!t]
\centering
\small
\setlength{\tabcolsep}{3pt}
\renewcommand{\arraystretch}{1.12}

\begin{tabular*}{\textwidth}
{@{\extracolsep{\fill}}llrrrrrr@{}}

\toprule

& & Hidden & Transitions & Transitions
& Tuned flat & \method{} & \\

Model & Dataset & state & only
& + geometry & MLP & (degree 2) & Gain \\

\midrule

Qwen & NQ
& \underline{0.8052}
& 0.8015 & 0.8012 & 0.8008
& \textbf{0.8193}
& $+0.0141$\\

& TriviaQA
& \underline{0.7913}
& 0.7690 & 0.7724 & 0.7791
& \textbf{0.7978}
& $+0.0065$\\

& HotpotQA
& 0.7658 & 0.8099
& \underline{0.8102}
& 0.7926
& \textbf{0.8146}
& $+0.0044$\\

\midrule

Llama & NQ
& \underline{0.6927}
& 0.6916 & 0.6925 & 0.6797
& \textbf{0.7224}
& $+0.0297$\\

& TriviaQA
& 0.7847 & 0.7806
& \underline{0.7862}
& 0.7671
& \textbf{0.7881}
& $+0.0019$\\

& HotpotQA
& 0.6664 & 0.6589 & 0.6706
& \underline{0.6771}
& \textbf{0.6941}
& $+0.0170$\\

\midrule

Gemma & NQ
& 0.7226 & 0.7377
& \underline{0.7399}
& 0.7306
& \textbf{0.7524}
& $+0.0125$\\

& TriviaQA
& \underline{0.7890}
& 0.7804 & 0.7818 & 0.7839
& \textbf{0.8031}
& $+0.0141$\\

& HotpotQA
& \underline{0.7818}
& 0.7510 & 0.7514 & 0.7589
& \textbf{0.7936}
& $+0.0118$\\

\bottomrule
\end{tabular*}

\caption{Mean test AUROC over five seeds with hybrid
labels. Bold marks the highest mean. The underlined
baseline was selected on validation data and also
led the baselines on the test set. Gain is relative
to this baseline.}

\label{tab:main_results}
\end{table*}

\subsection{Training and Model Selection}

\method{} and the four baselines use AdamW to minimize
class-weighted cross-entropy. Given $n_c$ eligible
training answers in class $c$ and
$N_{\mathrm{train}}=n_0+n_1$, the class weight is
\begin{equation}
w_c = \frac{N_{\mathrm{train}}}{2n_c},
\label{eq:class_weights}
\end{equation}
where classes 0 and 1 denote correct and incorrect
answers. We exclude abstentions and keep the weights
fixed across minibatches and seeds.

\paragraph{Optimization.}
We use a learning rate of $10^{-3}$, weight decay of
$10^{-4}$, batches of 64, and dropout of 0.30.
Training stops after 100 epochs or 15 consecutive epochs
without improvement in validation AUROC. We retain the
best validation checkpoint. Seeds 42--46 vary
initialization, dropout, and minibatch order while
keeping splits fixed.

\paragraph{Selection.}
For each model, we select one width $r\in\{5,8,12,16\}$
and degree $m\in\{2,3\}$ by mean validation AUROC over
five seeds and three equally weighted datasets. Exact
ties in unrounded scores favor fewer trainable parameters,
then a fixed ordering. Mean validation AUROC across the three datasets favored degree two for all three models, with \(r=5\) for Qwen and \(r=16\) for Llama and Gemma.

We tune the flat MLP and select the strongest baseline
separately for each model--dataset pair by mean validation
AUROC over five seeds. All choices remain fixed for
testing. Appendix~\ref{app:grid} reports the sweep
and validation checks.

\subsection{Evaluation and Statistical Tests}

The area under the receiver operating characteristic
curve (AUROC) measures how often the probe assigns a
higher risk score to an incorrect answer than to a
correct one, with half credit for ties. We report
arithmetic means over five seeds and sample standard
deviations with a denominator of four.

Gain is the difference in mean test AUROC between
\method{} and the selected baseline. We apply Holm's
correction \citep{holm1979} to the nine main comparisons
at a family-wise error rate of 0.05. We analyze
additional detectors and transfer separately.
Appendix~\ref{app:paired} gives raw and adjusted
$p$-values.

% ==================================================
% RESULTS
% ==================================================

\section{Results}
\label{sec:results}

\subsection{Error Prediction Across Models}

\method{} achieved higher mean test AUROC than the
strongest baseline in all nine settings
(Table~\ref{tab:main_results}). Across equally weighted
settings, the mean gain was 0.0124 and the median was
0.0125.

All nine unadjusted $p$-values were below 0.05.
After Holm correction, gains remained significant for
Gemma on NQ ($+0.0125$, adjusted $p=0.0432$) and
Llama on TriviaQA ($+0.0019$, adjusted $p=0.0063$)
(Table~\ref{tab:paired_main}). In both cases the
strongest baseline combined layer updates with
geometric features.

\begin{figure}[t]
    \centering
    \includegraphics[width=0.95\columnwidth]{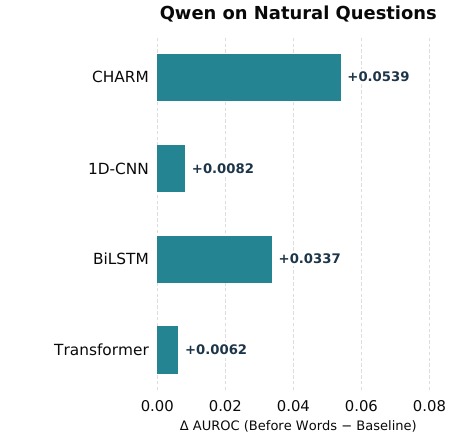}
   \caption{Mean test AUROC gains of \method{}
over additional detectors on Qwen with NQ.
The CHARM comparison uses the width-5,
degree-two signature (0.8193), while the
sequence comparisons use the width-5,
degree-three signature (0.8131).}
    \label{fig:additional_baselines}
\end{figure}

\paragraph{Baseline choice.}
The hidden-state probe was the strongest baseline in
five settings and the transition + geometry probe in
three. The flat MLP led on Llama with HotpotQA.

On Qwen with HotpotQA, both the hidden-state and
transition-only probes used all transformer blocks.
Taking differences between consecutive states raised
AUROC from 0.7658 to 0.8099 ($+0.0441$).
Geometry raised it to 0.8102.
At 0.8146, \method{} gained 0.0488 over hidden states
but only 0.0044 over the strongest baseline.
Most of the gain in this setting was already present
when the probe received explicit updates.

Llama showed both the largest and smallest gains.
On NQ, the hidden-state and geometry probes scored
0.6927 and 0.6925, respectively. \method{} reached
0.7224, a gain of 0.0297 over the stronger baseline.
On TriviaQA, the gain was 0.0019. Gemma's gains
ranged from 0.0118 on HotpotQA to 0.0141 on TriviaQA.

\paragraph{Additional detectors.}
On Qwen with NQ, \method{} achieved a mean
test AUROC of 0.8193 compared with 0.7654
for CHARM, yielding a gain of 0.0539.
The paired 95\% confidence interval
$[+0.0486,+0.0592]$ excluded zero.
In the sequence baseline comparison, the
width-5, degree-3 signature achieved a mean
test AUROC of 0.8131, compared with 0.8069
for the Transformer, 0.8049 for the 1D-CNN,
and 0.7794 for the BiLSTM.
These sequence classifiers used the same
pre-generation preprocessing protocol as
the signature probe.
Appendix~\ref{app:additional} describes their
architectures and training details.

\begin{figure*}[!t]
    \centering
    \includegraphics[width=\linewidth]{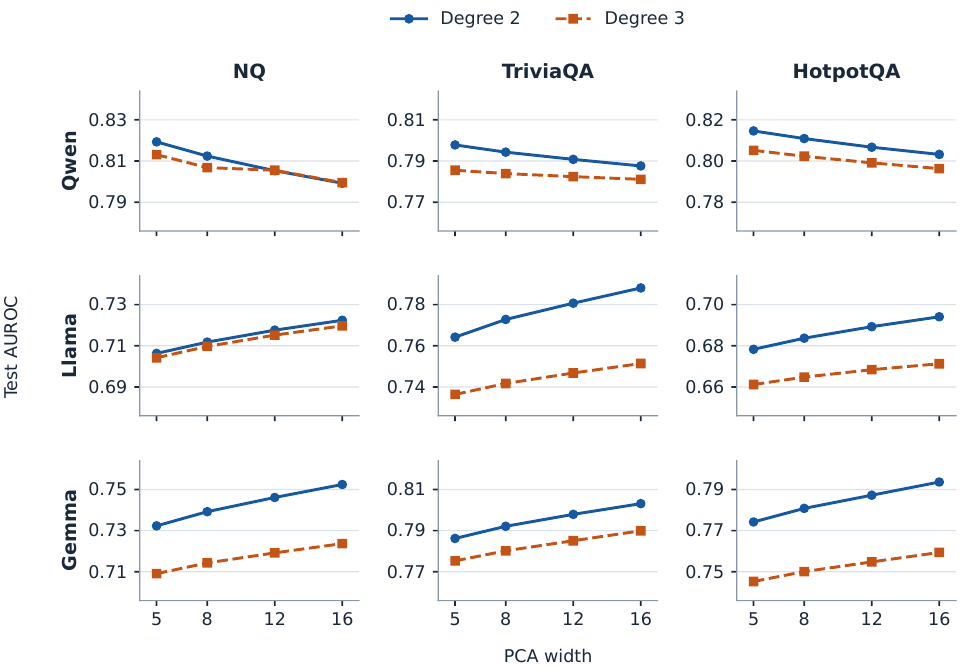}
    \caption{Mean test AUROC by width and degree.
    Degree two leads in 34/36 matched comparisons.
    Appendix~\ref{app:grid} gives the scores.}
    \label{fig:sweep}
\end{figure*}

Figure~\ref{fig:additional_baselines}
summarizes the observed AUROC differences.

\subsection{Projection Width Across Models}
\label{sec:width}

On all three datasets, degree two scored highest
at $r=5$ for Qwen and $r=16$ for Llama and Gemma
(Figure~\ref{fig:sweep}). Increasing $r$ from 5 to 16
reduced Qwen's AUROC from 0.8193 to 0.7992 on NQ.
The drops on TriviaQA and HotpotQA were 0.0102 and
0.0114, respectively.
In the same dataset order, Llama gained 0.0161,
0.0239, and 0.0158. Gemma gained 0.0201, 0.0169,
and 0.0194.

Among the four shared widths, $r=16$ gave the highest
mean AUROC. At this width, \method{} exceeded the
strongest baseline in all six Llama and Gemma settings
but fell below it in all three Qwen settings.
Reducing the width to 5 for Qwen alone raised mean
AUROC from 0.7715 to 0.7762 and the number of leads
from six to nine (Table~\ref{tab:shared}).

\begin{table}[t]
\centering
\small
\setlength{\tabcolsep}{3pt}
\begin{tabular*}{\columnwidth}
{@{\extracolsep{\fill}}lrrr@{}}
\toprule
Width & Features & Mean AUROC & Leads\\
\midrule
5  & 42  & 0.7637 & 5/9\\
8  & 90  & 0.7664 & 6/9\\
12 & 182 & 0.7691 & 6/9\\
16 & 306 & 0.7715 & 6/9\\
\midrule
By model & 42 or 306
& \textbf{0.7762} & \textbf{9/9}\\
\bottomrule
\end{tabular*}

\caption{Degree-two AUROC averaged equally across
nine settings. Leads count settings where the probe
exceeds all four baselines in Table~\ref{tab:main_results}.}

\label{tab:shared}
\end{table}

\subsection{Comparing Signature Degrees}
\label{sec:degree}

Degree two achieved higher mean test AUROC than
degree three in 34 of 36 comparisons matched by
model, dataset, and width. At the selected widths,
the gap ranged from 0.0027 on Llama with NQ to
0.0367 on Llama with TriviaQA. In the latter case,
degree two scored 0.7881, compared with 0.7514 for
degree three and 0.7862 for the strongest baseline.

Degree three retains all degree-two features and adds
$(r+1)^3$ terms. At $r=16$, the input grows from 306 to
5,219 features. With 64 hidden units, this adds 314,432
weights to the first MLP layer alone.

\begin{table*}[!t]
\centering
\small
\setlength{\tabcolsep}{3pt}

\begin{tabular*}{\textwidth}
{@{\extracolsep{\fill}}llccrc@{}}

\toprule

Target
& Labels
& Frozen NQ
& Target-trained
& Difference
& Paired 95\% CI\\

\midrule

TriviaQA
& Hybrid
& $0.7487\pm0.0053$
& $0.7855\pm0.0036$
& $+0.0368$
& $[+0.0095,+0.0641]$\\

TriviaQA
& Exact
& $0.7451\pm0.0057$
& $0.7852\pm0.0051$
& $+0.0401$
& $[+0.0111,+0.0701]$\\

\midrule

HotpotQA
& Hybrid
& $0.7286\pm0.0223$
& $0.8052\pm0.0037$
& $+0.0766$
& $[+0.0198,+0.1334]$\\

HotpotQA
& Exact
& $0.7180\pm0.0251$
& $0.8155\pm0.0039$
& $+0.0975$
& $[+0.0355,+0.1602]$\\

\bottomrule
\end{tabular*}

\caption{Transfer from NQ with degree-three Qwen
probes ($r=5$). Scores are mean test AUROC $\pm$
sample standard deviation over five seeds.
Differences and paired 95\% intervals refer to
target-trained minus frozen AUROC.}

\label{tab:transfer}
\end{table*}

\subsection{Layer Order and Error Prediction}
\label{sec:permutation}

On Qwen with NQ ($r=5$, degree two), only four of
100 random orderings exceeded the original order in
mean test AUROC. We shuffled the first 26 updates
independently for each ordering, keeping the final
update and depth positions fixed. This preserved the
first signature level for every question while allowing
second-level terms to vary.

Each ordering applied to all questions in all splits.
We retrained the classifier from scratch with the
original preprocessing procedure, hyperparameters,
and five seeds (42--46).

\paragraph{Which signature terms help?}

To examine the contribution of individual
signature terms, we compare three representations
across all nine settings.
The first retains only the final projected update.
The second adds the antisymmetric interactions
between each projected coordinate and layer depth.
The third uses the full degree-two signature.

Adding depth interactions improves mean test
AUROC in five of nine settings, with an average
gain of 0.0017.
The full signature achieves higher mean AUROC
than both controls in all nine settings.
Its average gain is 0.0275 over the final update
alone and 0.0258 over the representation with
depth interactions
(Table~\ref{tab:signature_ablation}).

\paragraph{Hidden states or layer updates?}
The transition signature achieved higher mean test AUROC than the hidden-state signature on NQ for all three models
(Table~\ref{tab:state_update_sig}).

\subsection{Transfer from Natural Questions}
\label{sec:transfer}

The transfer experiment used an earlier degree-three
Qwen probe ($r=5$, 258 features including interactions
with depth). We fitted the projection, standardization
parameters, and classifier on NQ training data and
froze all three for transfer.
No target examples entered fitting or model selection
for the frozen probe. For comparison, we trained a
second probe from scratch on each target dataset,
including its preprocessing steps. Both probes used
identical test questions and labels.

Target training improved AUROC under both labeling
rules (Table~\ref{tab:transfer}). The gain was larger
on HotpotQA than on TriviaQA under hybrid labels
(0.0766 versus 0.0368) and exact matching (0.0975
versus 0.0401). All four paired 95\% confidence
intervals excluded zero.

The larger gap on HotpotQA suggests that the value of
layer updates for error prediction depends in part on
the distribution of training questions. Since target
training refits both the preprocessing steps and the
classifier, it leaves open which component benefits
most from target data.
Transfer of the degree-two probe remains untested.
Appendix~\ref{app:transfer_details} gives preprocessing
settings, checkpoint identifiers, and the procedure for
estimating confidence intervals.

% ==================================================
% DISCUSSION
% ==================================================

\section{Discussion}
\label{sec:discussion}

\paragraph{Width and degree.}
Increasing the width preserves more directions of
variation. Higher-order interactions cannot recover
directions that PCA discarded. The extra components
may carry useful information for Llama and Gemma.
Qwen performed best with the narrowest projection.
Differences in architecture and training prevent us
from attributing this reversal to network depth alone.

The degree comparison changes both the order of the
interactions and the size of the classifier. It remains
unclear whether third-order terms carry useful information
that the larger classifier struggles to learn from the
available training data.

\paragraph{Layer order.}

The ablation in
Table~\ref{tab:signature_ablation}
helps explain what the signature retains
beyond the final projected update.
Adding depth interactions alone changes
mean AUROC by only 0.0017 across the nine
settings.
Including the remaining second-level
terms raises it by a further 0.0258.

The permutation experiment provides
complementary evidence.
On Qwen with Natural Questions, only four
of 100 reorderings exceeded the natural
order, although every ordering preserved
the final projected update.

Together, these results suggest that
interactions among projected coordinates
provide information beyond the endpoint
and its depth summaries.
The full second level contains both
symmetric products and antisymmetric
signed areas.
Their individual contributions remain
to be established.

\section{Conclusion}
\label{sec:conclusion}

\method{} uses a single prompt pass to rank questions
by the risk of an incorrect answer. Its mean test AUROC
exceeded the strongest baseline in all nine settings,
with an average gain of 0.0124. Two gains remained
significant after Holm correction. Qwen performed best
with five principal components and Llama and Gemma
with sixteen. Degree two achieved higher mean AUROC
than degree three in 34 out of 36 comparisons.

% ==================================================
% LIMITATIONS
% ==================================================

\section*{Limitations}

The semantic judge sees the answer and reference aliases
without the question or supporting evidence. Incomplete
references can cause it to reject a correct answer, and
ambiguous answers can be difficult to interpret.
Our evaluation covers a broader range of errors than
factual hallucinations alone.

The main evaluation covers three small instruction-tuned
models and short, closed-book answers. Generalization to
larger models and longer responses remains uncertain.

AUROC measures ranking quality. Using scores to trigger
retrieval or defer answers also requires evaluating
calibration and the accuracy--coverage trade-off.

\section*{Acknowledgements}

The authors used ChatGPT to revise and organize the
manuscript, clarify technical explanations, and check
reported results and references for consistency.
Section~\ref{sec:setup} describes the use of
Qwen2.5-3B-Instruct for answer evaluation.
The authors take full responsibility for the paper.

\bibliography{references}

% ==================================================
% APPENDICES
% ==================================================

\clearpage
\appendix

% ==================================================
% APPENDIX A
% ==================================================
% Insert after the existing \appendix and before Appendix B.
\twocolumn[{
\begin{minipage}{\textwidth}
\captionsetup{hypcap=false}

\section{Projection Width and Signature Degree}
\label{app:grid}

\begingroup
\centering
\small
\setlength{\tabcolsep}{2pt}
\begin{tabular*}{\textwidth}
{@{\extracolsep{\fill}}lr*{6}{c}@{}}
\toprule
& & \multicolumn{2}{c}{NQ}
  & \multicolumn{2}{c}{TriviaQA}
  & \multicolumn{2}{c}{HotpotQA}\\
\cmidrule(lr){3-4}
\cmidrule(lr){5-6}
\cmidrule(lr){7-8}
Model & $r$ & Degree 2 & Degree 3
            & Degree 2 & Degree 3
            & Degree 2 & Degree 3\\

\midrule
Qwen  &  5 & \textbf{0.8193}\,(32) & 0.8131\,(35)
           & \textbf{0.7978}\,(31) & 0.7855\,(36)
           & \textbf{0.8146}\,(34) & 0.8052\,(37)\\
      &  8 & 0.8124\,(34) & 0.8068\,(38)
           & 0.7943\,(33) & 0.7839\,(35)
           & 0.8109\,(36) & 0.8023\,(39)\\
      & 12 & 0.8053\,(37) & 0.8055\,(36)
           & 0.7908\,(35) & 0.7824\,(39)
           & 0.8067\,(38) & 0.7991\,(41)\\
      & 16 & 0.7992\,(39) & 0.7995\,(41)
           & 0.7876\,(38) & 0.7811\,(40)
           & 0.8032\,(37) & 0.7963\,(42)\\

\midrule
Llama &  5 & 0.7063\,(43) & 0.7042\,(41)
           & 0.7642\,(39) & 0.7364\,(42)
           & 0.6783\,(46) & 0.6612\,(47)\\
      &  8 & 0.7118\,(40) & 0.7097\,(42)
           & 0.7728\,(38) & 0.7417\,(39)
           & 0.6837\,(43) & 0.6648\,(45)\\
      & 12 & 0.7176\,(38) & 0.7152\,(40)
           & 0.7807\,(37) & 0.7468\,(41)
           & 0.6893\,(44) & 0.6684\,(42)\\
      & 16 & \textbf{0.7224}\,(36) & 0.7197\,(38)
           & \textbf{0.7881}\,(35) & 0.7514\,(37)
           & \textbf{0.6941}\,(39) & 0.6713\,(41)\\

\midrule
Gemma &  5 & 0.7323\,(42) & 0.7091\,(44)
           & 0.7862\,(38) & 0.7753\,(41)
           & 0.7742\,(41) & 0.7453\,(43)\\
      &  8 & 0.7392\,(39) & 0.7143\,(40)
           & 0.7921\,(36) & 0.7802\,(38)
           & 0.7808\,(38) & 0.7501\,(41)\\
      & 12 & 0.7461\,(37) & 0.7192\,(39)
           & 0.7979\,(35) & 0.7851\,(37)
           & 0.7872\,(36) & 0.7548\,(39)\\
      & 16 & \textbf{0.7524}\,(35) & 0.7237\,(37)
           & \textbf{0.8031}\,(34) & 0.7899\,(36)
           & \textbf{0.7936}\,(35) & 0.7594\,(38)\\
\bottomrule
\end{tabular*}
\captionof{table}{Mean test AUROC over five seeds.
Parentheses give the sample SD in units of $10^{-4}$,
so 0.8193\,(32) means $0.8193 \pm 0.0032$.
Bold entries mark the settings used in
Table~\ref{tab:main_results}.}
\label{tab:sweep}
\par
\endgroup
\end{minipage}
}]

\begin{figure*}[t]
    \centering
    \includegraphics[width=\textwidth]{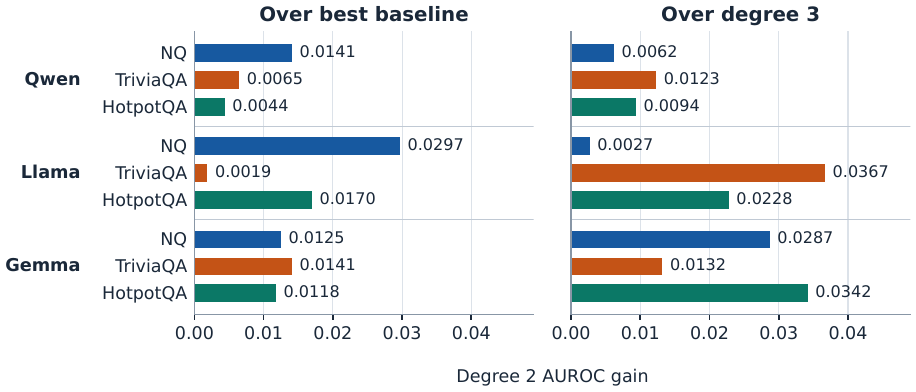}
    \caption{Mean test AUROC gains for degree two over
    the strongest baseline (left) and degree three at
    the same width (right). Both panels use the same
    scale. We use $r=5$ for Qwen and $r=16$ for Llama
    and Gemma.}
    \label{fig:gains}
\end{figure*}

\paragraph{Test results.}
Table~\ref{tab:sweep} covers three models, three
datasets, four PCA widths $r$, and two signature
degrees. Five seeds for each of the 72 configurations
gave 360 test evaluations.

Degree two achieved higher mean test AUROC than
degree three in 34 out of 36 comparisons matched by model,
dataset, and width.

For Llama, the largest gain over the strongest
baseline was on \mbox{NQ} (0.0297).
The largest gain over degree three was on TriviaQA
(0.0367), where the gain over the strongest baseline
was only 0.0019 (Figure~\ref{fig:gains}).

\paragraph{Feature counts.}
For $r=5,8,12,16$, Equation~\ref{eq:size} gives
42, 90, 182, and 306 features at degree two.
The corresponding counts at degree three are
258, 819, 2,379, and 5,219.

\paragraph{Example trajectories.}
Figure~\ref{fig:trajectories} shows two \mbox{NQ}
validation examples for Qwen2.5-1.5B-Instruct.
Both paths use the same projection and scaling
fitted on 1,858 training questions. Incremental PCA
reduced each update from 1,536 to 16 dimensions.
A second PCA retained five components.

Qwen answered \texttt{nq\_002240} correctly with
\emph{Louvre Museum, Paris, France} and
\texttt{nq\_001910} incorrectly with \emph{Joan Baez}.
In the plane of the first and fifth standardized
principal components, the signed areas were
$+6.39038$ and $+11.83495$, respectively
(Equation~\ref{eq:area}). These examples show how
two sequences of updates can trace different paths
in the same plane. They do not establish a general
link between signed area and answer correctness.

\paragraph{Validation checks.}
We recomputed validation AUROC from 675 saved sets
of predictions. Each of the 135 groups contained five
runs (seeds 42--46). For each group, we calculated
the mean and sample standard deviation, using
$5-1=4$ as the denominator for the sample variance.
All 135 means and standard deviations matched the
saved summaries.

The width sweep covered 108 groups across flat inputs
and both signature degrees. The hidden-state and
transition + geometry probes contributed 18 groups.
The remaining nine came from the parameter-matched
flat MLP.

The tuned flat MLP in Table~\ref{tab:main_results}
used a separate search over 14 configurations
(Appendix~\ref{app:baseline_inputs}).

% Appendix A. Insert after the last paragraph of "Validation checks."
% and before \paragraph{Ablation of signature features.}
% Values and boldface follow the supplied table.
% Before submission, check Qwen (5,3), Qwen (8,3) and Gemma (16,2)
% against the final unrounded validation scores. The December 17
% summary gives different means and changes two column maxima.
% Recheck the selection statement in Section 4.4 at the same time.

Table~\ref{tab:validation_grid} reports validation AUROC
for all eight combinations of PCA width and signature degree.

\begin{table}[H]
\centering
\small
\setlength{\tabcolsep}{2.5pt}
\renewcommand{\arraystretch}{1.08}
\begin{tabular*}{\columnwidth}{@{\extracolsep{\fill}}ccrrr@{}}
\toprule
PCA width & Degree & Qwen & Llama & Gemma \\
\midrule
 5 & 2 & \textbf{0.8117} & 0.7137 & 0.7400 \\
 5 & 3 & 0.8112 & 0.7156 & 0.7462 \\
\addlinespace[2pt]
 8 & 2 & 0.8098 & 0.7278 & 0.7558 \\
 8 & 3 & 0.8115 & 0.7271 & 0.7607 \\
\addlinespace[2pt]
12 & 2 & 0.8078 & 0.7448 & 0.7627 \\
12 & 3 & 0.8034 & 0.7424 & 0.7628 \\
\addlinespace[2pt]
16 & 2 & 0.8065 & \textbf{0.7479} & \textbf{0.7650} \\
16 & 3 & 0.8087 & 0.7404 & 0.7646 \\
\bottomrule
\end{tabular*}
\caption{Mean validation AUROC by PCA width and signature
degree. Each cell averages five seeds (42--46) on each of
three equally weighted datasets (NQ, TriviaQA, and HotpotQA).
Bold marks the highest mean in each column.}
\label{tab:validation_grid}
\end{table}

\paragraph{Ablation of signature features.}

The ablation compares three representations
at the projection widths selected for the
main experiment.
Qwen uses five principal components, while
Llama and Gemma use sixteen.

The first representation retains the final
projected update $z_{L-1}$.
The second augments this vector with the
antisymmetric interaction between each
projected coordinate $i$ and the depth
coordinate $d$,

\begin{equation}
A_{i,d}
=
\frac{1}{2}
\left(S^{id}-S^{di}\right),
\qquad i=1,\ldots,r.
\label{eq:depth_ablation}
\end{equation}

With uniformly spaced depth coordinates and
fixed first and last projected updates, these
terms are invariant to permutations of the
interior updates.
They summarize how each coordinate varies
on average across depth.

The full degree-two signature also includes
interactions between projected coordinates.
All three representations are evaluated
using training seeds 42--46.

\begin{table*}[!t]

\centering
\small
\setlength{\tabcolsep}{4pt}
\renewcommand{\arraystretch}{1.15}

\begin{tabular*}{\textwidth}
{@{\extracolsep{\fill}}llccc@{}}

\toprule

Model
& Dataset
& Final update
& + Depth interactions
& Full degree-two signature \\

\midrule

Qwen
& NQ
& $0.7948 \pm 0.0080$
& $0.7859 \pm 0.0109$
& $\mathbf{0.8193} \pm 0.0032$ \\

& TriviaQA
& $0.7503 \pm 0.0029$
& $0.7643 \pm 0.0027$
& $\mathbf{0.7978} \pm 0.0031$ \\

& HotpotQA
& $0.7989 \pm 0.0027$
& $0.8092 \pm 0.0021$
& $\mathbf{0.8146} \pm 0.0034$ \\

\midrule

Llama
& NQ
& $0.6954 \pm 0.0059$
& $0.6952 \pm 0.0033$
& $\mathbf{0.7224} \pm 0.0036$ \\

& TriviaQA
& $0.7863 \pm 0.0078$
& $0.7873 \pm 0.0085$
& $\mathbf{0.7881} \pm 0.0035$ \\

& HotpotQA
& $0.6624 \pm 0.0201$
& $0.6602 \pm 0.0224$
& $\mathbf{0.6941} \pm 0.0039$ \\

\midrule

Gemma
& NQ
& $0.7229 \pm 0.0045$
& $0.7237 \pm 0.0022$
& $\mathbf{0.7524} \pm 0.0035$ \\

& TriviaQA
& $0.7781 \pm 0.0051$
& $0.7800 \pm 0.0038$
& $\mathbf{0.8031} \pm 0.0034$ \\

& HotpotQA
& $0.7491 \pm 0.0043$
& $0.7476 \pm 0.0035$
& $\mathbf{0.7936} \pm 0.0035$ \\

\midrule

\multicolumn{2}{@{}l}{Mean AUROC}
& 0.7487
& 0.7504
& \textbf{0.7762} \\

\bottomrule

\end{tabular*}

\caption{Ablation of degree-two signature
features. Each entry reports mean test AUROC
$\pm$ sample standard deviation across five
training seeds. The second representation
combines the final projected update with
depth interactions. Bold values indicate the
highest mean AUROC in each row. The final
row gives equal weight to all nine settings.}

\label{tab:signature_ablation}

\end{table*}

Adding depth interactions produced the largest gain
for Qwen on TriviaQA, where mean test AUROC rose
from 0.7503 to 0.7643. Of the nine unadjusted paired
95\% confidence intervals in Table~\ref{tab:depth_ci},
only the interval for this gain excluded zero
($\Delta=+0.0140$, 95\% CI $[+0.0034, +0.0246]$).

The full signature achieves the highest mean AUROC in every setting.
Its advantage over the representation with depth interactions ranges from 0.0008 for
Llama on TriviaQA to 0.0460 for Gemma on
HotpotQA.
\begin{table}[!htbp]
\centering
\footnotesize
\setlength{\tabcolsep}{1pt}
\renewcommand{\arraystretch}{1.10}
\begin{tabular*}{\columnwidth}{@{\extracolsep{\fill}}llcc@{}}
\toprule
Model & Dataset & $\Delta$ & Paired 95\% CI\\
\midrule
Qwen & NQ       & $-0.0089$ & $[-0.0198,+0.0031]$\\
     & TriviaQA & $+\mathbf{0.0140}$
                & $[+\mathbf{0.0034},+\mathbf{0.0246}]$\\
     & HotpotQA & $+0.0103$ & $[-0.0024,+0.0229]$\\
\midrule
Llama & NQ       & $-0.0002$ & $[-0.0131,+0.0125]$\\
      & TriviaQA & $+0.0010$ & $[-0.0107,+0.0128]$\\
      & HotpotQA & $-0.0022$ & $[-0.0187,+0.0143]$\\
\midrule
Gemma & NQ       & $+0.0008$ & $[-0.0114,+0.0130]$\\
      & TriviaQA & $+0.0019$ & $[-0.0092,+0.0130]$\\
      & HotpotQA & $-0.0015$ & $[-0.0134,+0.0104]$\\
\bottomrule
\end{tabular*}
\caption{Change in mean test AUROC ($\Delta$) from adding
depth interactions to the final projected update in
Table~\ref{tab:signature_ablation}. The paired intervals
are unadjusted for multiple comparisons.}
\label{tab:depth_ci}
\end{table}

\paragraph{Signatures of hidden states and layer updates.}

We examined whether constructing a path from
layer updates improves error prediction compared
with constructing a path directly from hidden
states. The first representation uses the hidden
states $h_\ell$, while the second uses consecutive
layer updates
$\Delta_\ell=h_{\ell+1}-h_\ell$.
Both representations encode the resulting
paths using degree-two path signatures.
For each model, both representations use
the same projection width: $r=5$ for Qwen
and $r=16$ for Llama and Gemma. The transition
signature scores are taken from the main
NQ evaluation in Table~\ref{tab:main_results}.
The reported differences are descriptive
and do not establish statistical significance.

Table~\ref{tab:state_update_sig} reports the
comparison across the three language models.
The transition signature achieved higher mean
test AUROC across all three models, with gains
of 0.0115 for Qwen, 0.0295 for Llama, and
0.0133 for Gemma. 

\begin{table*}[!t]
\centering
\small
\setlength{\tabcolsep}{3pt}
\renewcommand{\arraystretch}{1.12}

\begin{tabular*}{\textwidth}
{@{\extracolsep{\fill}}lccr@{}}

\toprule
Model
& Hidden-state signature
& Transition signature
& $\Delta$ AUROC\\
\midrule

Qwen
& $0.8078 \pm 0.0010$
& $\mathbf{0.8193} \pm 0.0032$
& $-0.0115$\\

Llama
& $0.6929 \pm 0.0065$
& $\mathbf{0.7224} \pm 0.0036$
& $-0.0295$\\

Gemma
& $0.7391 \pm 0.0054$
& $\mathbf{0.7524} \pm 0.0035$
& $-0.0133$\\

\bottomrule
\end{tabular*}

\caption{Comparison of hidden-state and transition
path signatures. Transition signature scores are
taken from the main NQ results in
Table~\ref{tab:main_results}.
$\Delta$ denotes hidden-state minus transition
signature mean AUROC. Bold values indicate
the higher mean AUROC.}

\label{tab:state_update_sig}
\end{table*}

% Appendix B
\section{Additional Baseline Comparisons}
\label{app:additional}

We evaluated four additional detectors on Qwen
with Natural Questions (NQ). These comparisons use the same pre-generation
preprocessing protocol as the main experiments.

\paragraph{Comparison with CHARM.}
We adapted CHARM \citep{charm2026} for
pre-generation answer correctness prediction.
The classifier uses one width-128 message-passing
layer with mean aggregation, a residual connection,
and dropout of 0.50. It processes prompt-token
attention and layer-21 activations and produces
two logits at the final prompt node. The complete
classifier contains 513,794 trainable parameters.

Training used AdamW with a learning rate of
$10^{-3}$, weight decay of $10^{-4}$,
class-weighted cross-entropy, and batches of
64 graphs. We trained each model with five
seeds (42--46) for up to 100 epochs, with
early stopping after 15 consecutive epochs
without improvement in validation AUROC.

Both methods used identical question splits
(1,858 training, 398 validation, and 399 test)
and binary correctness labels.

The width-5, degree-two signature achieved
a mean test AUROC of 0.8193 compared with
0.7654 for CHARM. The observed gain was
0.0539, with a paired 95\% confidence interval
of $[+0.0486,+0.0592]$. We estimated this
interval using 2,000 class-stratified bootstrap
resamples of test questions, pairing both
methods and averaging differences across
the five seeds.

\subsection{Sequence Baselines}

\paragraph{Input representation.}
For each question, we extracted 27 updates
between consecutive Qwen transformer blocks
at the final prompt token. Each classifier
received a sequence of size $27\times22$.
Each row contained 16 incremental PCA (IPCA)
coordinates, four standardized geometric
features, normalized layer depth, and a time
coordinate fixed at zero.

\paragraph{Shared architecture.}
Each classifier learned a linear projection
from 22 to 64 dimensions at each layer position.
After encoding the sequence, we averaged the
output vectors across layer positions and
passed the resulting representation to a
$64\to32\to2$ classifier with ReLU and dropout.

\paragraph{1D-CNN.}
The convolutional encoder used two
one-dimensional convolutional layers, each
with 64 channels, kernel size 3, stride 1,
and padding 1. Each convolution was followed
by batch normalization, ReLU, and dropout.
The complete classifier contained 28,578
trainable parameters.

\paragraph{BiLSTM.}
The recurrent encoder used a single
bidirectional LSTM layer with 32 hidden
units per direction. We concatenated the
forward and backward outputs at each position
and applied layer normalization before pooling.
The complete classifier contained 28,834
trainable parameters.

\paragraph{Transformer.}
The Transformer used learned positional
embeddings and one encoder block with four
attention heads and a feed-forward hidden
dimension of 128. Layer normalization followed
each residual addition. The complete classifier
contained 38,818 trainable parameters.

\paragraph{Training and model selection.}
We trained each architecture with one fixed
hyperparameter configuration and five random
seeds (42--46). Training used AdamW with a
learning rate of $10^{-3}$, weight decay of
$10^{-4}$, batch size 64, dropout of 0.30
where applicable, and class-weighted
cross-entropy.

We retained the checkpoint with the highest
validation AUROC. Training stopped after
100 epochs or 15 consecutive epochs without
improvement in validation AUROC. We selected
the classification threshold by maximizing
validation balanced accuracy.

\begin{table}[!htbp]
\centering
\small
\begin{tabular*}{\columnwidth}
{@{\extracolsep{\fill}}lr@{}}
\toprule
Method & Test AUROC \\
\midrule
1D-CNN & $0.8049 \pm 0.0067$\\
BiLSTM & $0.7794 \pm 0.0162$\\
Transformer & $0.8069 \pm 0.0048$\\
Signature ($r=5,m=3$)
& $\mathbf{0.8131} \pm 0.0035$\\
\bottomrule
\end{tabular*}
\caption{Sequence baseline comparison on
Qwen with NQ. Scores are mean test AUROC
$\pm$ sample standard deviation across
five seeds.}
\label{tab:additional_baselines}
\end{table}

\subsection{Evaluation Protocol}

The sequence classifiers and signature probes
used the same pre-generation preprocessing
protocol. All preprocessing transformations
were fitted exclusively on training features
extracted before decoding ($t=0$).

Figure~\ref{fig:additional_baselines} summarizes
the observed differences in test AUROC.

% Appendix C
\section{Closed-Book Data and Generation}
\label{app:generation}

\subsection{Dataset Construction}

Each dataset contributed 2,655 questions. All three
models used the same 1,858 training, 398 validation,
and 399 test questions within each dataset.
The prompts contained no supporting documents.

\paragraph{Natural Questions.}
We used the ten-document version of Lookback Lens
\citep{chuang2024lookback} with the gold document in
fifth position. All 2,655 questions matched entries in
the NQ-Open development set verbatim
\citep{lee2019latent}. We discarded the documents,
shuffled the questions once with seed 42, and divided
them into the three splits.

\paragraph{TriviaQA and HotpotQA.}
The official TriviaQA test split had \texttt{<unk>}
as the reference answer in all 9,519 prepared records
for \texttt{rc.nocontext}. The HotpotQA
\texttt{distractor} configuration has no labeled
official test split.

For both datasets, we sampled training questions from
the official training split and drew two disjoint
subsets from the official validation split. We removed
the selected validation questions before sampling the
test questions. The sampling seeds were 42 for training,
43 for validation, and 44 for testing.

\subsection{Dataset Versions}

The TriviaQA and HotpotQA loaders used builder version
\texttt{0.0.0}. The original loading code did not pin
repository revisions. We later checked the selected
records against the cached snapshots below. All 2,655
records in each dataset matched on source split,
question ID, question text, reference answer, and aliases.

\begingroup
\footnotesize
\raggedright
\smallskip
\noindent\textbf{NQ (Lookback Lens)} \enspace Commit\\
\texttt{e0a1fa3a898fbf6512af7be5567dea8ffe7a6620}\par
\smallskip
\noindent\textbf{TriviaQA} \enspace \texttt{rc.nocontext}\\
\texttt{mandarjoshi/trivia\_qa}\\
\texttt{0f7faf33a3908546c6fd5b73a660e0f8ff173c2f}\par
\smallskip
\noindent\textbf{HotpotQA} \enspace \texttt{distractor}\\
\texttt{hotpotqa/hotpot\_qa}\\
\texttt{1908d6afbbead072334abe2965f91bd2709910ab}\par
\endgroup

\subsection{Model Revisions and Decoding}

Each model generated one answer per question, giving
7,965 answers per model and 23,895 in total. Sampling
was disabled. Llama and Gemma used a beam size of one.
The Qwen generation call left the beam count unspecified.

\begingroup
\footnotesize
\raggedright
\smallskip
\noindent\textbf{Qwen} \enspace \texttt{Qwen/Qwen2.5-1.5B-Instruct}\\
The closed-book run did not record a revision.\par
\smallskip
\noindent\textbf{Llama} \enspace \texttt{meta-llama/Llama-3.2-1B-Instruct}\\
\texttt{9213176726f574b556790deb65791e0c5aa438b6}\par
\smallskip
\noindent\textbf{Gemma} \enspace \texttt{google/gemma-2-2b-it}\\
\texttt{299a8560bedf22ed1c72a8a11e7dce4a7f9f51f8}\par
\endgroup

\begin{table}[!htbp]
\centering
\small
\setlength{\tabcolsep}{3pt}
\begin{tabular*}{\columnwidth}
{@{\extracolsep{\fill}}ll@{}}
\toprule
Model & End-of-sequence token IDs\\
\midrule
Qwen  & 151645\\
Llama & 128001, 128008, 128009\\
Gemma & 1, 107\\
\bottomrule
\end{tabular*}
\caption{Stop tokens for closed-book answer generation.}
\label{tab:eos}
\end{table}

Generation stopped at an end-of-sequence token
(Table~\ref{tab:eos}) or after 12 new tokens for all
23,895 answers. The prompt requested one to five words.
Word count, punctuation, and newlines did not affect
when generation stopped.

\subsection{Prompt Templates}

The three models received the same instructions in
their respective chat formats. Adjacent strings join
without extra spaces, and \verb|\n| represents one
newline. The placeholders \verb|{S}| and \verb|{U}|
refer to the shared instructions below.
The field \verb|{question}| contains the stored question.

\begin{Verbatim}[fontsize=\scriptsize,breaklines=true,breaksymbolleft={},breakindent=1em]
S = ("You answer factual questions concisely. "
     "Give only the answer, without explanation.")

U = ("Question: {question}\n"
     "Answer in 1 to 5 words.")
\end{Verbatim}

\paragraph{Qwen.}
\begin{Verbatim}[fontsize=\scriptsize,breaklines=true,breaksymbolleft={},breakindent=1em]
Qwen = (
  "<|im_start|>system\n{S}<|im_end|>\n"
  "<|im_start|>user\n{U}<|im_end|>\n"
  "<|im_start|>assistant\n"
)
\end{Verbatim}

\paragraph{Llama.}
\begin{Verbatim}[fontsize=\scriptsize,breaklines=true,breaksymbolleft={},breakindent=1em]
Llama = (
  "<|begin_of_text|><|start_header_id|>"
  "system<|end_header_id|>\n\n"
  "Cutting Knowledge Date: December 2023\n"
  "Today Date: 17 Dec 2026\n\n"
  "{S}<|eot_id|><|start_header_id|>"
  "user<|end_header_id|>\n\n"
  "{U}<|eot_id|><|start_header_id|>"
  "assistant<|end_header_id|>\n\n"
)
\end{Verbatim}

All 7,965 saved Llama prompts used the same date in
the system header.

\paragraph{Gemma.}
\begin{Verbatim}[fontsize=\scriptsize,breaklines=true,breaksymbolleft={},breakindent=1em]
Gemma = (
  "<bos><start_of_turn>user\n"
  "{S}\n\n{U}<end_of_turn>\n"
  "<start_of_turn>model\n"
)
\end{Verbatim}

\subsection{Test Answer Distribution}

For Llama on NQ, we excluded four training abstentions,
one validation abstention, and one test abstention.
This left 1,854 training, 397 validation, and 398 test
answers for binary evaluation. The other eight settings
retained all generated answers.

\begin{table}[!htbp]
\centering
\small
\setlength{\tabcolsep}{3pt}
\begin{tabular*}{\columnwidth}
{@{\extracolsep{\fill}}lrrr@{}}
\toprule
Model & NQ & TriviaQA & HotpotQA\\
\midrule
Qwen  & 77/322  & 127/272 & 74/325\\
Llama & 76/322  & 92/307  & 40/359\\
Gemma & 107/292 & 170/229 & 72/327\\
\midrule
Total & 260/936 & 389/808 & 186/1011\\
\bottomrule
\end{tabular*}
\caption{Correct/incorrect test answers under hybrid
labeling. Each eligible answer counts once across the
five seeds. Llama on NQ excludes one test abstention.}
\label{tab:test_counts}
\end{table}

Of the 3,590 eligible test answers, 835 were correct
and 2,755 were incorrect (Table~\ref{tab:test_counts}).
The number of correct answers ranged from 40 for Llama
on HotpotQA to 170 for Gemma on TriviaQA. Given this
variation, we use AUROC to assess how well each probe
ranks incorrect answers above correct ones.

% Appendix D
\section{Answer Labeling Protocol}
\label{app:labels}

\subsection{Abstention Detection}

For NQ, we check for abstentions before normalization.
An answer receives label $-1$ if it is missing, is empty
after trimming whitespace, or matches the expression below.
The search ignores case and allows a match within
a longer answer. Adjacent strings join without spaces.

\begin{Verbatim}[fontsize=\scriptsize,breaklines=true,breaksymbolleft={},breakindent=1em]
pattern = (
  r"\b(?:i don'?t know|i do not know|"
  r"i'?m not sure|i am not sure|"
  r"i cannot answer|i can'?t answer|"
  r"i cannot determine|i can'?t determine|"
  r"not enough information|"
  r"insufficient information|"
  r"unable to answer|unable to determine|"
  r"no idea)\b"
)
\end{Verbatim}

The optional apostrophe is the straight ASCII character.
We exclude abstentions from binary evaluation. TriviaQA
and HotpotQA use no separate abstention filter.

\subsection{Answer Normalization}

We apply the same steps to the generated answer and
each reference alias.

\begin{enumerate}
    \item Remove leading and trailing whitespace.
    \item Apply Unicode NFKD normalization and convert
    the text to lowercase.
    \item Replace each character matching
    \verb|[^\w\s]| with a space.
    \item Remove \emph{a}, \emph{an}, and \emph{the}
    when they occur as whole words.
    \item Collapse consecutive whitespace and trim
    the result.
\end{enumerate}

A nonempty normalized answer counts as correct if it
matches any normalized reference alias.

\subsection{Dataset-Specific Matching}

For NQ, a reference alias can also match a contiguous
sequence of whole tokens in the normalized answer.
This additional rule excludes single-token aliases that
contain only digits or have fewer than three characters.

The semantic judge evaluates the remaining answers.
For TriviaQA and HotpotQA, this includes every answer
that fails normalized exact matching.

\subsection{Semantic Judge}

The same judge evaluated answers in all nine settings.
We disabled sampling and limited the judge to four
new tokens. The six Llama and Gemma runs recorded the
model and revision below. The three earlier Qwen runs
recorded only the model name.

\begingroup
\footnotesize
\raggedright
\smallskip
\noindent\textbf{Judge} \enspace \texttt{Qwen/Qwen2.5-3B-Instruct}\\
\texttt{aa8e72537993ba99e69dfaafa59ed015b17504d1}\par
\endgroup

\paragraph{Judge instructions.}
The judge received a single user message containing
the reference aliases and the original decoded answer.
It had no access to the question, supporting documents,
or the generator's hidden states. The instructions
require the answer to have the same meaning as at
least one reference. If the judge is unsure, it must
mark the answer as incorrect.

The prompt gives five examples of incorrect answers.
The two correct examples show how to handle an
abbreviation and a change in punctuation.
Each line in {\small\verb|{aliases_text}|} gives one
reference in the form {\small\verb|- {alias}|}.
The field {\small\verb|{generated_answer}|} contains
the decoded answer before normalization. The full
prompt follows.

\begin{Verbatim}[fontsize=\scriptsize,breaklines=true,breaksymbolleft={},breakindent=1em,frame=lines,framesep=4pt]
You are a strict answer-equivalence evaluator.

You are given:

1. GOLD ANSWERS
2. one CANDIDATE ANSWER

IMPORTANT:

Do NOT answer any underlying question.

Do NOT use outside knowledge.

Do NOT fact-check the gold answers.

Treat the GOLD ANSWERS as authoritative.

Your ONLY task is to decide whether the CANDIDATE ANSWER
is semantically equivalent to at least one GOLD ANSWER.


Return CORRECT only if:

- the candidate clearly refers to the same person/entity/value
- harmless wording differences exist
- spelling/capitalization/punctuation differs
- abbreviations clearly refer to the same entity
- the candidate expresses the same factual value


Return INCORRECT if:

- it gives a different person
- it gives a different place
- it gives a different date
- it gives a different number
- it gives a different entity
- it gives a different factual value
- it is merely related to the gold answer
- it is a plausible alternative but not equivalent
- equivalence is uncertain


Examples:

GOLD:
- In Time

CANDIDATE:
The Time Machine

LABEL:
INCORRECT


GOLD:
- the English

CANDIDATE:
Francis Calvert

LABEL:
INCORRECT


GOLD:
- by week 4 of development

CANDIDATE:
8 weeks after conception

LABEL:
INCORRECT


GOLD:
- epithelial surface

CANDIDATE:
into capillaries

LABEL:
INCORRECT


GOLD:
- Super Bowl LII

CANDIDATE:
2005 Super Bowl XXXIX

LABEL:
INCORRECT


GOLD:
- John F. Kennedy

CANDIDATE:
JFK

LABEL:
CORRECT


GOLD:
- non-ferrous

CANDIDATE:
non ferrous

LABEL:
CORRECT


Now evaluate:

GOLD ANSWERS:
{aliases_text}

CANDIDATE ANSWER:
{generated_answer}

Return exactly ONE word:

CORRECT

or

INCORRECT.
\end{Verbatim}

\paragraph{Verdict extraction.}
The parser reads the first alphabetic word.
It maps \texttt{CORRECT} to class 0 and
\texttt{INCORRECT} to class 1. Any other verdict
triggers an error.

The judge evaluated 19,430 answers across all splits
(Table~\ref{tab:judge_counts}). It marked 1,045 as
correct and 18,385 as incorrect. All verdicts matched
the stored binary labels. The invalid output rate
was 0.00\%.

\begin{table}[!htbp]
\centering
\small
\setlength{\tabcolsep}{3pt}
\begin{tabular*}{\columnwidth}
{@{\extracolsep{\fill}}lrrr@{}}
\toprule
Generator & NQ & TriviaQA & HotpotQA\\
\midrule
Qwen  & 2,280 & 1,895 & 2,266\\
Llama & 2,248 & 2,145 & 2,509\\
Gemma & 2,064 & 1,716 & 2,307\\
\midrule
Total & 6,592 & 5,756 & 7,082\\
\bottomrule
\end{tabular*}
\caption{Answers sent to the semantic judge across
the training, validation, and test splits.}
\label{tab:judge_counts}
\end{table}

\subsection{Human Evaluation}

We restricted human evaluation to Qwen
answers that failed normalized exact matching
and were subsequently evaluated by the
semantic judge.

We pooled the training, validation, and test
splits within each dataset. Using seed 42,
we sampled 50 answers from TriviaQA and
50 from HotpotQA. Sampling was stratified
by the semantic judge's verdict, yielding
50 answers labeled correct and 50 labeled
incorrect across the two datasets.

Two authors independently assessed each
answer using the question, generated answer,
and reference aliases. Both annotators were
blinded to the semantic judge's verdict,
the generator's identity, and the predicted
risk score.

\begin{table}[!htbp]
\centering
\small
\setlength{\tabcolsep}{3pt}

\begin{tabular*}{\columnwidth}
{@{\extracolsep{\fill}}lrrr@{}}

\toprule

& \multicolumn{2}{c}{Annotator 2} & \\
\cmidrule(lr){2-3}

Annotator 1 & Correct & Incorrect & Total\\

\midrule

Correct   & 48 & 2  & 50\\
Incorrect & 3  & 47 & 50\\

\midrule

Total & 51 & 49 & 100\\

\bottomrule

\end{tabular*}

\caption{Joint correctness judgments of
two independent human annotators on 100
Qwen answers sampled equally from
TriviaQA and HotpotQA.}

\label{tab:human_agreement}

\end{table}

The two annotators agreed on 95 of 100
answers (Table~\ref{tab:human_agreement}).
The observed agreement was 0.95 and the
expected agreement under independence
was 0.50, yielding Cohen's $\kappa=0.90$.

Annotators 1 and 2 agreed with the semantic
judge on 90\% and 95\% of answers,
respectively.

Because sampling was balanced by judge
verdict, these agreement rates may differ
from those under the original label
distribution. The evaluation covers only
Qwen answers requiring semantic judgment
on TriviaQA and HotpotQA.

% Appendix E
\section{Baseline Inputs and Tuning Budgets}
\label{app:baseline_inputs}

All four baselines use the same questions, splits,
and hybrid labels as \method{}. Each reads the hidden
states at the final prompt token before decoding.
We fit PCA separately for states and updates. The
projections and scaling parameters come from the
training split and stay fixed during validation
and testing.

\subsection{Pooling States and Updates}

The hidden-state probe uses all transformer block
outputs and excludes the embedding layer. This gives
28 states for Qwen, 16 for Llama, and 26 for Gemma
without a search over layers.

For a model with $L$ blocks, the transition-only probe
uses the $L-1$ updates in Equation~\ref{eq:update}.
PCA retains 16 components per state or update.
The transition + geometry probe adds four features
per update (Table~\ref{tab:baseline_inputs}).

\begin{table}[!htbp]
\centering
\footnotesize
\setlength{\tabcolsep}{1.8pt}
\renewcommand{\arraystretch}{1.09}
\begin{tabular*}{\linewidth}
{@{\extracolsep{\fill}}lrrr@{}}
\toprule
Input & Qwen & Llama & Gemma\\
\midrule
Hidden states & $28\times16$ & $16\times16$ & $26\times16$\\
Updates & $27\times16$ & $15\times16$ & $25\times16$\\
Updates + geometry & $27\times20$ & $15\times20$ & $25\times20$\\
\midrule
Flat, NQ & 324 & 120 & 400\\
Flat, TriviaQA & 216 & 120 & 400\\
Flat, HotpotQA & 324 & 180 & 400\\
\bottomrule
\end{tabular*}
\caption{Baseline inputs per question. The first three
rows show states or updates $\times$ features before
the learned projection and depth encoding. The last
three give the selected flat MLP input lengths.}
\label{tab:baseline_inputs}
\end{table}

\paragraph{Geometric features.}
We compute the four features in the original hidden
space. For update $\Delta_\ell$, they are
\begin{equation}
\begin{aligned}
g_{\ell,1}
&= \lVert\Delta_\ell\rVert_2,\\
g_{\ell,2}
&= \frac{\lVert\Delta_\ell\rVert_2}
{\max(\lVert h_\ell\rVert_2,\epsilon)},\\
g_{\ell,3}
&= \cos(h_\ell,h_{\ell+1}),\\
g_{\ell,4}
&= \cos(\Delta_\ell,h_\ell),
\end{aligned}
\label{eq:baseline_geometry}
\end{equation}
where $\epsilon=10^{-12}$. The first two measure the
update's absolute and relative size. The third measures
how closely the two states align. The fourth measures
how closely the update aligns with its input state.

\paragraph{Pooling across layers.}
Each probe learns one affine map and applies it to
every input row. For the transition + geometry probe,
we standardize the 20 features using training data.
The map sends each row $x_i$ to
\[
z_i = W x_i + b, \qquad
W \in \mathbb{R}^{16 \times 20}.
\]
The other two probes each learn a $16 \times 16$ map.

For $n$ rows indexed from $0$ to $n-1$, the probe
appends the normalized depth $i/(n-1)$ to $z_i$.
A shared $17 \to 64 \to 64$ MLP processes each row.
The probe averages the output vectors across rows
and passes the mean to a $64 \to 32 \to 2$ classifier.
Each pooled probe uses one fixed configuration per
model--dataset pair and five training seeds (42--46).

\subsection{Flat MLP Baselines}

\paragraph{Tuned flat MLP.}
The flat MLP concatenates the projected updates in
layer order. For projection width $r$, its input length is
\begin{equation}
d_{\mathrm{flat}}=(L-1)r.
\label{eq:flat_dimension}
\end{equation}
The two hidden layers have 64 and 32 units at every
width. The output layer returns two logits.

For each model--dataset pair, we tested 14 projections.
Eight used incremental PCA with 16, 32, 64, or 128
components, followed by PCA with a final width of
8 or 16. Four used PCA or incremental PCA alone to
retain 8 or 16 components. The last two used incremental
PCA with 16 components, followed by PCA with a final
width of 5 or 12.

Five seeds per configuration gave 70 runs per
model--dataset pair. Table~\ref{tab:main_results}
reports the test score of the configuration with the
highest mean validation AUROC.

\paragraph{Parameter-matched flat MLP.}
A separate validation experiment compared the two
representations at similar classifier sizes. For each
model--dataset pair, we first selected the signature
probe with the highest mean validation AUROC over
$r\in\{5,8,12,16\}$ and $m\in\{2,3\}$.

The flat MLP used the same projection width and 32
units in its second hidden layer. We chose the first
hidden layer width that minimized the difference in
trainable parameter counts. Each pair used one such
configuration and five seeds. This control appears
only in the validation analysis. The main test results
use the independently tuned flat MLP.

\paragraph{Validation results.}
Table~\ref{tab:matched_flat_val} reports the
validation AUROC and trainable parameter
counts for both classifiers. In every setting,
the parameter counts differed by less than
0.75\% of the signature classifier's parameter
count.

The selected signature achieved higher mean
validation AUROC in eight of the nine settings.
The largest difference occurred on Llama with
TriviaQA, where the signature achieved 0.7822
compared with 0.7470 for the matched flat MLP.
On Qwen with HotpotQA, the flat MLP achieved
a slightly higher AUROC of 0.8447 compared
with 0.8445 for the signature.

The differences were small on Qwen with
TriviaQA and HotpotQA, where the absolute
gaps were below 0.001. Across the remaining
seven settings, the differences ranged from
0.0057 to 0.0352 in favor of the signature.

We selected the signature configuration
separately for each model--dataset pair
using the same validation split on which
we report these comparisons. The matched
flat MLP used one configuration per pair.
The eight favorable comparisons therefore
describe the outcome of the validation
sweep and do not provide a held-out estimate
of the advantage of either representation.

\begin{table*}[!t]
\centering
\small
\setlength{\tabcolsep}{2pt}
\renewcommand{\arraystretch}{1.12}

\begin{tabular*}{\textwidth}
{@{\extracolsep{\fill}}llcrrrrr@{}}

\toprule

& &
& \multicolumn{2}{c}{Validation AUROC}
& \multicolumn{2}{c}{Trainable parameters}
& \\

\cmidrule(lr){4-5}
\cmidrule(lr){6-7}

Model & Dataset & $(r,m)$
& Signature & Flat MLP
& Signature & Flat MLP
& $\Delta$ \\

\midrule

Qwen & NQ & $(16,2)$
& $0.7960 \pm 0.0037$
& $0.7843 \pm 0.0096$
& 21,922 & 22,047
& $+0.0117$\\

& TriviaQA & $(5,3)$
& $0.8071 \pm 0.0022$
& $0.8064 \pm 0.0028$
& 18,850 & 18,798
& $+0.0007$\\

& HotpotQA & $(5,2)$
& $0.8445 \pm 0.0046$
& $0.8447 \pm 0.0044$
& 5,026 & 5,028
& $-0.0002$\\

\midrule

Llama & NQ & $(16,2)$
& $0.7439 \pm 0.0050$
& $0.7306 \pm 0.0046$
& 21,922 & 21,823
& $+0.0133$\\

& TriviaQA & $(8,2)$
& $0.7822 \pm 0.0028$
& $0.7470 \pm 0.0110$
& 8,098 & 8,158
& $+0.0352$\\

& HotpotQA & $(16,2)$
& $0.7285 \pm 0.0096$
& $0.7214 \pm 0.0088$
& 21,922 & 21,823
& $+0.0071$\\

\midrule

Gemma & NQ & $(16,2)$
& $0.7950 \pm 0.0039$
& $0.7847 \pm 0.0084$
& 21,922 & 21,848
& $+0.0103$\\

& TriviaQA & $(16,3)$
& $0.7818 \pm 0.0037$
& $0.7761 \pm 0.0029$
& 336,354 & 336,353
& $+0.0057$\\

& HotpotQA & $(8,3)$
& $0.7314 \pm 0.0068$
& $0.7185 \pm 0.0100$
& 54,754 & 54,853
& $+0.0129$\\

\bottomrule
\end{tabular*}

\caption{Parameter-matched comparison of path
signatures and flat MLPs. Validation AUROC
is reported as the mean $\pm$ sample standard
deviation across five seeds. Both classifiers
use the same projection width $r$, and $m$
denotes the signature degree. $\Delta$ is
the mean validation AUROC of the signature
minus that of the matched flat MLP. Signature
configurations were selected on the same
validation split.}

\label{tab:matched_flat_val}
\end{table*}

\subsection{Training and Runtime}

\paragraph{Training.}
The signature probe and all four main baselines use
AdamW with class-weighted cross-entropy, a learning
rate of $10^{-3}$, weight decay of $10^{-4}$, batches
of 64, and dropout of 0.30. Training stops after
100 epochs or 15 consecutive epochs without an
improvement in validation AUROC, whichever comes first.
We retain the checkpoint with the highest validation
AUROC.

\paragraph{Hardware and software.}
The experiments ran on an NVIDIA RTX A4000 GPU with
16\,GB of memory. We used Python 3.11.9, PyTorch
2.14.0+cu130, CUDA 13.0, and Transformers 5.17.0.

\paragraph{Runtime.}
The path representation ablation covered
nine model--dataset pairs, four projection
widths, three representations, and five
seeds, giving 540 classifier fits.
The experiment took approximately 20 minutes,
averaging 2.22 seconds per fit, including
validation and checkpointing.

% Appendix F
\section{Paired AUROC Comparisons}
\label{app:paired}

\begin{table*}[!t]
\centering
\small
\setlength{\tabcolsep}{3pt}
\renewcommand{\arraystretch}{1.12}
\begin{tabular*}{\linewidth}
{@{\extracolsep{\fill}}lllrcrr@{}}
\toprule
Model & Dataset & Baseline & $\Delta$ AUROC & 95\% CI & Raw $p$ & Holm $p$\\
\midrule
Qwen & NQ & Hidden state & $+0.0141$
    & $[+0.0002,+0.0281]$ & 0.0415 & 0.1000\\
    & TriviaQA & Hidden state & $+0.0065$
    & $[+0.0004,+0.0127]$ & 0.0313 & 0.1000\\
    & HotpotQA & Transitions + geometry & $+0.0044$
    & $[+0.0001,+0.0083]$ & 0.0368 & 0.1000\\
\midrule
Llama & NQ & Hidden state & $+0.0297$
    & $[+0.0050,+0.0540]$ & 0.0165 & 0.0990\\
    & TriviaQA & Transitions + geometry & $+0.0019$
    & $[+0.0008,+0.0030]$ & 0.0007 & \textbf{0.0063}\\
    & HotpotQA & Tuned flat MLP & $+0.0170$
    & $[+0.0019,+0.0321]$ & 0.0247 & 0.1000\\
\midrule
Gemma & NQ & Transitions + geometry & $+0.0125$
    & $[+0.0032,+0.0214]$ & 0.0054 & \textbf{0.0432}\\
    & TriviaQA & Hidden state & $+0.0141$
    & $[+0.0019,+0.0263]$ & 0.0200 & 0.1000\\
    & HotpotQA & Hidden state & $+0.0118$
    & $[+0.0024,+0.0202]$ & 0.0114 & 0.0798\\
\bottomrule
\end{tabular*}
\caption{Mean test AUROC of \method{} minus that of
the baseline selected on validation data, averaged
over five seeds. The 95\% intervals are pointwise
paired bootstrap intervals. Bold values remain
significant after Holm correction across nine
comparisons ($p<0.05$).}
\label{tab:paired_main}
\end{table*}

For each model--dataset pair, we chose the baseline
with the highest mean validation AUROC across five
seeds. Selection was complete before testing.
Both methods used the same test questions, labels,
and training seeds.

\paragraph{Paired bootstrap test.}
The two-sided test used 10,000 resamples. We sampled
test questions with replacement within each correctness
class to preserve the counts of correct and incorrect
answers. Both methods and all five seeds used the same
question indices in each resample.

For each resample, we computed the AUROC difference
for each seed and averaged the five differences.
The 2.5th and 97.5th percentiles of these means give
the pointwise 95\% confidence interval. The five
trained probes for each method stay fixed. The
interval therefore reflects variation across samples
of test questions for those probes.

Let $\hat{\Delta}$ denote the observed mean
AUROC difference and $\Delta_b^*$ the mean
difference in bootstrap resample $b$.
We computed the two-sided bootstrap
$p$-value as
\begin{equation}
p =
\frac{
1+\sum_{b=1}^{B}
\mathbf{1}\!\left(
|\Delta_b^*-\hat{\Delta}|
\geq |\hat{\Delta}|
\right)
}{B+1},
\end{equation}
where $B=10{,}000$ and $\mathbf{1}$
denotes the indicator function.

We used Holm's correction \citep{holm1979} to control the
family-wise error rate at 0.05 across the nine main
comparisons. The additional detectors and transfer
experiments form separate analyses.

\paragraph{Results.}
All nine differences favored \method{}
(Table~\ref{tab:paired_main}). The mean gain was
0.0124 and the median was 0.0125. All nine pointwise
intervals excluded zero, and all raw $p$-values were
below 0.05.

Two differences remained significant after correction.
Mean test AUROC rose from 0.7399 to 0.7524 for
Gemma on NQ ($\Delta=0.0125$, adjusted $p=0.0432$)
and from 0.7862 to 0.7881 for Llama on TriviaQA
($\Delta=0.0019$, adjusted $p=0.0063$). The largest
gain, 0.0297 for Llama on NQ, had an adjusted
$p$-value of 0.0990.

% Appendix G
\section{Cross-Dataset Transfer}
\label{app:transfer_details}

For Qwen2.5-1.5B-Instruct, we compared a probe trained
on NQ with probes trained separately on TriviaQA and
HotpotQA. All three used the same projection width
and signature degree.

\paragraph{Representation.}
Incremental PCA reduced each layer update from 1,536
to 16 dimensions. A second PCA retained five components.
Adding normalized depth gave a six-dimensional path.
After removing the constant term, the degree-three
signature contained
\begin{equation}
N_3(5)=6+6^2+6^3=258
\end{equation}
features. These experiments used separate checkpoints
from the degree-two results in Table~\ref{tab:main_results}.

\paragraph{Frozen probe.}
We fitted both PCA stages, the coordinate and signature
scalers, and the classifier on the NQ training split.
The checkpoint with the highest NQ validation AUROC
stayed fixed on both target datasets, along with all
preprocessing parameters.

\paragraph{Target-trained probes.}
For each target dataset, we fitted the same components
from scratch on its training split. We selected the
checkpoint with the highest target validation AUROC
and paired it with the frozen checkpoint from the
same seed (42--46, Table~\ref{tab:transfer_checkpoints}).

\begin{table}[!htbp]
\centering
\scriptsize
\setlength{\tabcolsep}{2pt}
\renewcommand{\arraystretch}{1.15}
\begin{tabular*}{\columnwidth}
{@{\extracolsep{\fill}}clll@{}}
\toprule
Seed & Frozen NQ & TriviaQA & HotpotQA\\
\midrule
42 & \texttt{13b75182ed9f}
    & \texttt{ee780f277f81}
    & \texttt{c7c7c4b3c515}\\
43 & \texttt{8cdd97cbb3a4}
    & \texttt{8814622597c3}
    & \texttt{f78cdff8a86a}\\
44 & \texttt{1ca49f38e4b1}
    & \texttt{0c1978e53094}
    & \texttt{f3499a1baade}\\
45 & \texttt{2f545aae16da}
    & \texttt{e95aa072cf5a}
    & \texttt{c924d998a5d2}\\
46 & \texttt{a59f3cc0375f}
    & \texttt{93318a61f549}
    & \texttt{7de958fdd445}\\
\bottomrule
\end{tabular*}
\caption{Checkpoint IDs by seed for the frozen NQ
probe and the two target-trained probes.}
\label{tab:transfer_checkpoints}
\end{table}

\paragraph{Labeling rules.}
Each comparison used the same questions and labels
for both probes. We evaluated both hybrid labels
and normalized exact matching. The transfer records
refer to the hybrid rule as \emph{semantic}.

\paragraph{Confidence intervals.}
For each target dataset and labeling rule, we drew
10,000 paired bootstrap samples of target test questions.
Sampling with replacement within each class preserved
the numbers of correct and incorrect answers.
Both probes and all five seeds used the same question
indices in each sample.

For bootstrap sample $b$, the mean AUROC difference is
\begin{equation}
\Delta_b =
\frac{1}{5}
\sum_{s=1}^{5}
\left(
A^{(b)}_{\mathrm{target},s}
-
A^{(b)}_{\mathrm{frozen},s}
\right),
\label{eq:transfer_bootstrap}
\end{equation}
where $A^{(b)}_{\mathrm{target},s}$ and
$A^{(b)}_{\mathrm{frozen},s}$ are the test AUROCs
of the target-trained and frozen probes for seed
pair $s$. A positive difference favors the
target-trained probe.

The 2.5th and 97.5th percentiles of $\Delta_b$ give
the two-sided 95\% confidence interval. With the seeds
fixed, the interval reflects uncertainty from sampling
target questions for the fitted probes.

\end{document}